\pdfoutput=1
\documentclass[runningheads,a4paper]{llncs}

\usepackage[T1]{fontenc}
\usepackage{lmodern}
\usepackage{graphicx}
\usepackage{float}
\usepackage[british]{babel}

\usepackage{booktabs}
\usepackage{todonotes}
\usepackage{xcolor}
\usepackage{paralist}
\usepackage{cite}
\usepackage{listings}
\usepackage{microtype}

\lstdefinelanguage{SPARQL}{
  morekeywords={PREFIX, SELECT, WHERE, FILTER, OPTIONAL, BIND, ORDER, BY, DESC, ASC, a},
  sensitive=true,
  morestring=[b]",
  morestring=[b]',
}
\newcommand*\rdf{\lstinline[
  breaklines=true,
  breakatwhitespace=false,
  basicstyle=\ttfamily\footnotesize
]}
\newcommand{\rdfsplit}[2]{\rdf{#1}\allowbreak\rdf{#2}}
\usepackage{xstring}
\usepackage{url}

\usepackage[colorlinks,linkcolor=blue,urlcolor=blue,citecolor=blue]{hyperref}
\usepackage{cleveref}
    \crefname{figure}{Fig.}{Figs.}
    \Crefname{figure}{Figure}{Figures}
    \crefname{section}{Sec.}{Secs.}
    \Crefname{section}{Section}{Sections}
    \crefname{table}{Table}{Tables}
    \Crefname{table}{Table}{Tables}

\makeatletter
\renewcommand\section{\@startsection{section}{1}{\z@}%
  {-14pt \@plus -4pt \@minus -4pt}%
  {7pt \@plus 4pt \@minus 4pt}%
  {\normalfont\large\bfseries}}
\renewcommand\subsection{\@startsection{subsection}{2}{\z@}%
  {-10pt \@plus -4pt \@minus -4pt}%
  {5pt \@plus 1pt \@minus 1pt}%
  {\normalfont\normalsize\bfseries}}
\renewcommand\subsubsection{\@startsection{subsubsection}{3}{\z@}%
  {-8pt \@plus -4pt \@minus -4pt}%
  {3pt \@plus 1pt \@minus 1pt}%
  {\normalfont\normalsize\itshape}}
\renewcommand\paragraph{\@startsection{paragraph}{4}{\z@}%
  {6pt\@plus 1pt\@minus 1pt}%
  {-0.5em}%
  {\normalfont\normalsize\itshape}}
\makeatother

\usepackage{silence}
\begin{document}
\title{MQTO: A Connector Ontology for Cross-Domain Manufacturing Quality Troubleshooting}
\titlerunning{MQTO: A Cross-Domain Connector Ontology}
\author{Stefan Bischof\inst{1}\orcidID{0000-0001-9521-8907} \and
Florian Rötzer\inst{2}\orcidID{0000-0003-2661-5575} \and
Erwin Filtz\inst{1}\orcidID{0000-0003-3445-0504} \and
Josiane Xavier Parreira\inst{1}\orcidID{0000-0002-3050-159X} \and
Simon Steyskal\inst{1}\orcidID{0000-0002-5183-2486} \and
Stephan Strommer\inst{2}\orcidID{0009-0009-9349-9683}}
\authorrunning{S. Bischof et al.}
\institute{Siemens AG Österreich, Vienna, Austria\\
\and
AIT Austrian Institute of Technology GmbH,
Vienna, Austria
}
\maketitle
\begin{abstract}
Manufacturing quality troubleshooting in discrete production requires integrating knowledge and evidence from quality management, process data, and production context, which are typically isolated in separate information silos.
This fragmentation makes root-cause analysis time-consuming, expert-dependent, and difficult to trace.
We introduce MQTO, the Manufacturing Quality Troubleshooting Ontology, a connector ontology that semantically links these silos through a bridging metric concept.
Derived from an industrial use case and developed using the Linked Open Terms methodology, MQTO aligns with established vocabularies for procedural knowledge, sensor data, and production context.
Evaluation results, covering syntactic and logical validation, FAIRness assessment (FOOPS!~score: 91\%), and competency-question coverage, confirm the ontology's correctness and applicability.
An application of MQTO in die-casting shows how troubleshooting procedures, data sources, and production context can be instantiated and queried in a realistic industrial scenario.
MQTO is publicly available at \url{https://w3id.org/mqto}.

\end{abstract}

\section{Introduction}
\label{sec:1-introduction}

\paragraph{Motivation.}
The increasing complexity of modern manufacturing systems, combined with stringent downstream OEM (Original Equipment Manufacturer) requirements, has made quality assurance and troubleshooting progressively more demanding.
In assembly-line settings, quick resolution of quality issues is critical, as disruptions either stop production or let faulty products continue downstream.
Yet troubleshooting still spans disconnected information silos for quality management, process data, and production context, which slows diagnosis and makes outcomes heavily dependent on scarce expert knowledge needed to connect these silos.
A shared semantic layer across these silos can make decision-relevant knowledge traceable and reusable.

\begin{figure}[t]
    \centering
    {\sffamily \tiny \def\svgwidth{0.8\linewidth}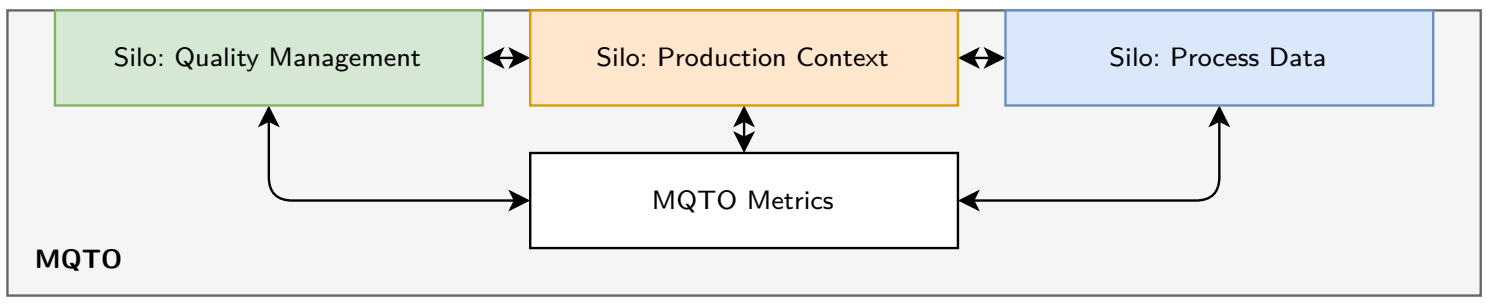}
    \caption{
        Cross-silo connection enabled by MQTO.
        Metrics are evaluated based on quantitative data, and linked to production context and quality management concepts.
    }
    \label{fig:graphical-abstract}
\end{figure}

\paragraph{Problem and gap.}
Currently, relevant knowledge is distributed across three largely separate information silos:
\begin{inparaenum}[(i)]
    \item
        Quality management, including knowledge and records for root-cause analysis (RCA), failure modes and countermeasures (for instance, FMEA~\cite{IEC60812} and 5-Why);
    \item
        Production context, including machines, materials, methods, etc.; and
    \item
        Process data, including measurements, observations, actuations, and IoT sensor/actuator context.
\end{inparaenum}
Existing ontologies typically model
        each silo in isolation, rather than providing the cross-silo connector required for RCA on both qualitative and quantitative evidence spread across them.
This paper introduces MQTO, the Manufacturing Quality Troubleshooting Ontology, a \emph{connector ontology}, i.e.\ a small ontology whose primary purpose is not to model a domain on its own but to align and link existing domain ontologies through a few targeted concepts and properties.
MQTO links the three information silos to enable traceable, queryable, and reusable cross-domain reasoning, operationalising the connector role through a metric concept that ties all three silos together (\cref{fig:graphical-abstract}) and connects qualitative process descriptions with quantitative data.
Such metrics can be derived, e.g., from Statistical Process Control or other KPIs.

\paragraph{Use case.}
We derive MQTO from a die-casting production line at TCG Unitech GmbH%
\footnote{TCG Unitech: \href{https://www.tcgunitech.com}{https://www.tcgunitech.com}}%
, building on prior work on a domain-specific semantic model for this setting~\cite{SENTIS2025}, in the course of the project DG~Assist%
\footnote{DG~Assist: \href{https://projekte.ffg.at/projekt/4641766}{https://projekte.ffg.at/projekt/4641766}}%
.
In this setting,
\begin{inparaenum}[(i)]
    \item the quality management silo comprises casting defects, process and equipment failures, and countermeasures and maintenance,
    \item process data comprises defect observations and measurement data, and
    \item production context comprises die-casting machines, tools, die-cast part IDs, etc.
\end{inparaenum}
Using MQTO, we explicitly define metrics that link the data and knowledge from these silos, thereby enabling defect-to-data traceability in die-casting.
Additionally, using production context, we separate process-general knowledge from machine-, tool-, and material-specific behaviour.

\paragraph{Contributions.}
To this end, this paper makes the following contributions:
\begin{enumerate}
    \item
        \textbf{MQTO ontology:} a manufacturing troubleshooting ontology that semantically links quality management, process data, and production context;
    \item
        \textbf{Implementation artefacts:} a machine-readable artefact set with documentation and FAIR-oriented metadata for reuse in industrial and research settings, available at \url{https://w3id.org/mqto};
    \item
        \textbf{Evaluation evidence:} an evaluation of ontology quality and utility through structural metrics, reasoning outcomes, and query-level evidence; and
    \item
        \textbf{Industrial application:} a die-casting example illustrating end-to-end traceability from casting defect observations and production context, through MQTO metrics, to RCA and maintenance.
\end{enumerate}
The MQTO ontology is relevant for manufacturing practice because it can reduce troubleshooting latency through decision support and RCA automation, improve consistency in countermeasure selection, because it provides a unified knowledge base, and support knowledge retention when experienced personnel are unavailable.
Furthermore, it can contribute to the reduction of scrap and energy-intensive reruns, and support workforce upskilling under skill shortages.
For the Semantic Web community, this work contributes a reusable cross-domain integration pattern, demonstrates alignment-based ontology engineering with established vocabularies, and enables answering competency questions that require joint reasoning across qualitative and quantitative evidence.

\paragraph{Paper structure.}
The remainder of the paper is organised as follows: \Cref{sec:2-related-work} reviews related work; \Cref{sec:3-requirements} presents the requirements; \Cref{sec:4-implementation} introduces the MQTO ontology and its modular alignments;
\Cref{sec:5-evaluation} presents the evaluation and maintenance information;
\Cref{sec:6-demonstration} demonstrates the die-casting use case;
and \Cref{sec:7-conclusion} concludes the paper.

\section{Related Work}
\label{sec:2-related-work}

We organise the related work into four groups:
\begin{inparaenum}[(i)]
    \item
        ontologies on equipment, quality, and defects;
    \item
        ontologies on maintenance and failure modes;
    \item
        ontologies on condition monitoring and analytics; and
    \item
        foundational and cross-domain ontologies.
\end{inparaenum}

\paragraph{Ontologies on equipment, quality, and defects.}
Several ontologies model manufacturing equipment and quality as a basis for monitoring and diagnosis.
ExtruOnt~\cite{extruont} provides a detailed OWL ontology for polymer extrusion machines, capturing components, spatial relations, and performance-related measurements in alignment with existing engineering vocabularies, but is intentionally scoped to a single machine type.
Complementing ExtruOnt's scope, a core ontology~\cite{core-production-equipment} for production equipment structures technical and technological aspects of equipment behaviour in intelligent production environments, enabling monitoring and forecasting of equipment states.
In the domain of metal additive manufacturing,
DefectOnt~\cite{defectont} formalises a taxonomy of process-induced defects and relates defect types to design, equipment, process, and material factors for logic-based diagnosis.
Nagy et~al.~\cite{wire-harness-onto} complement the preceding equipment- and defect-focused ontologies by adding an ontology-guided methodology for manufacturing-process analysis, providing a reproducible open-source benchmark, and demonstrating standards-aligned semantic integration and graph-based analytics as a reuse-oriented implementation template.
In parallel, Fleiner et~al.~\cite{Fleiner2025} propose a domain ontology for Ishikawa diagrams that captures fishbone diagrams as machine-readable RCA artefacts, including the represented causal knowledge and the process and provenance context of workshop-based diagram creation.
Kumar et~al.~\cite{ontologies-i4} survey the broader landscape of Industry~4.0 ontological resources and standardisation efforts, covering robotics-oriented core and extension ontologies and illustrating deployment scenarios, and in doing so highlight the need for application-level models that directly support analytics and decision-making in concrete production settings.
Taken together, the described works provide valuable foundations for equipment and defect modelling, reuse-oriented process-analysis methodology, and explicit RCA knowledge capture.
Our ontology follows these patterns by reusing standard sensor (process data) and industrial (production context) models and focusing on RCA-specific concepts such as indicators (metrics), failure modes, and countermeasures (quality management).
Beyond that, it provides links across these areas, addressing the need highlighted by Kumar et~al.

\paragraph{Ontologies on maintenance and failure modes.}
A second strand concentrates on failures, maintenance states, and work-order semantics.
The IOF-maint modular maintenance ontology introduces a compact, BFO-aligned vocabulary for required functions, failure processes and effects, maintenance states, activities, strategies, and work-order records, intended for reuse in data-driven industrial maintenance applications \cite{iof-maint-tech,iof-maint}.
Building on this foundation, Woods et~al.~\cite{maint-activity} derive seven core maintenance activity classes from large-scale maintenance work order
text, formalise these classes in a reference ontology, and use an application ontology with SWRL rules to cross-check activity labels against work-order context and costs.
Ren et~al.~\cite{data-evolution-dt} complement this line with an ontology-based governance model for product lifecycle management
that formalises lifecycle data evolution and shared knowledge exchange across stages.
Related work also addresses interoperability and data federation for predictive-maintenance pipelines across heterogeneous sources \cite{semantic-maintenance-model}.
These approaches provide valuable maintenance semantics, but stop short of an explicit, unified end-to-end model for RCA grounded in production context and process data.

\paragraph{Ontologies on condition monitoring and analytics.}
A third line of related work focuses on ontology-level modelling for monitoring and analysis tasks.
For prognostics, health management
and condition-monitoring use cases, a structured data ontology for industrial asset condition monitoring~\cite{structured-phm} was proposed, which defines contextual and temporal data structures to support machine-learning (ML) pipelines over heterogeneous sensor and operational data.
Furthermore, an ontology for time-series pattern recognition~\cite{ts-pattern-ontology} organises diagnostics, prognostics, and quality-control problems and relates them to data characteristics and ML techniques.
Adjacent contributions in process semantics model production logic rather than monitoring data directly: Kessler and Perzylo~\cite{kesslerFlexibleModelingExecution2024} use OWL ontologies to define abstract manufacturing process models that can be flexibly mapped to specific robot work-cells, and Jeleniewski et~al.~\cite{jeleniewskiParameterInterdependenciesKnowledge2024} formally capture interdependencies between process parameters using DIN~EN~61360 and the OpenMath ontology.
Together, these works improve semantic support for monitoring and process understanding, but they do not offer an explicit schema that grounds RCA efforts in metric deviations, process data, and production context.

\paragraph{Foundational and cross-domain ontologies.}
The above efforts are supported by foundational and cross-domain ontologies.
In our stack, LIS/IDO~\cite{ISO23726-OBI} and SOSA/SSN~\cite{SOSA-SSN} appear as directly reused resources, alongside PKO for procedural knowledge modelling~\cite{Carriero2025}.
We briefly discuss further foundational ontologies relevant to our task but not directly reused in MQTO.

At the upper level, BFO and IOF provide reusable, non-overlapping reference categories and industrial core modules, including maintenance-relevant vocabularies that support interoperability but still require application-level modelling for specific RCA decision support \cite{Arp2015BFO,iof-maint}.
At the representation level, ISO~15926 contributes lifecycle-oriented modelling patterns, while QUDT and PROV-O provide reusable semantics for unit-aware measurements and provenance, respectively \cite{ISO15926Overview,QUDT-QuantitiesUnits,PROVO-Rationale}.
At the digital-twin interface level, Semantic AAS formalises AAS structures for graph-based integration \cite{SemanticAAS}, and manufacturing-focused mid-level patterns such as MASON and MSDL are discussed in Industry~4.0 ontology surveys \cite{ontologies-i4}.
These foundations are essential enablers for our stack, but they do not replace an RCA ontology that explicitly connects process data, quality management, and production context in discrete manufacturing.

\section{Requirements}
\label{sec:3-requirements}
This work follows a competency-question-driven methodology informed by Linked Open Terms (LOT)~\cite{Poveda2022}, which prioritises reuse of existing ontological resources and explicit gap analysis, modelling only connector semantics where existing vocabularies do not suffice.
It balances formality with pragmatism and is suited to integration patterns across heterogeneous domains, such as the silos we connect: quality management, production context, and process data.
In line with LOT, requirements are specified through competency questions (CQs) and additional functional requirements (FRs); every design choice is justified through at least one of them.
The CQs and FRs were elicited from a deployed industrial system~\cite{SENTIS2025}, ensuring they reflect real troubleshooting needs rather than top-down design choices.

Elementary CQs, and modifiers for them, are listed in \cref{tab:elementary-cqs,tab:cq-modifiers}, respectively.
They can be combined into compound CQs that the ontology can answer.
Representative examples of such compound CQs are:
\begin{itemize}
    \item
        Which relevant variables are (not) measured for a given failure?
        (CQ-02, CQ-03)
    \item
        Which metrics are out of tolerance in a given context?
        (CQ-08, CQ-09, statusFilter, plantScope)
    \item
        Which metrics, associated with the failure mode ``porosity'' in the die-casting cell ``4115'', have not yet been computed?
        (CQ-02, CQ-09, plantScope, direction)
    \item
        Which metric values were calculated in a given time-frame and for which item history?
        (CQ-06, timeFilter, itemHistoryFilter)
    \item
        Which troubleshooting events occurred in a given time-frame, and which notes were recorded?
        (CQ-08, timeFilter, outputMode)
\end{itemize}

Beyond the CQs, \cref{tab:additional-requirements} lists FRs that capture design principles that may not naturally fit the CQ format but are essential for integration, modularity, and practical application.

\begin{table}[t]
\scriptsize
\centering
    \caption{Elementary CQs for MQTO.}
    \label{tab:elementary-cqs}
    \begin{tabular}{@{}p{0.9cm}p{11.3cm}@{}}
        \toprule
        CQ ID & Elementary CQ \\
        \midrule
        CQ-01 & Which causes are responsible for a given failure, and with what probability? \\
        CQ-02 & Which metrics and failures are related to each other? \\
        CQ-03 & Which signals, data, etc., are associated with a given metric? \\
        CQ-04 & Which failures occurred how often in a defined context? \\
        CQ-05 & Which countermeasures and execution steps are associated with a failure or were carried out? \\
        CQ-06 & What is the temporal progression of a given metric? Which data was it based on? \\
        CQ-07 & Which measurement and actuation data are available for a given item? \\
        CQ-08 & Which processes and items were active in a given context? \\
        CQ-09 & Which metrics have already been evaluated in a given context? \\
        CQ-10 & Which metrics triggered which failures? \\
        CQ-11 & Which method is used to calculate a given metric? \\
        CQ-12 & Which countermeasures are most likely to resolve a given failure, and in what sequence should they be taken? \\
        CQ-13 & Which detected failures or suggested countermeasures were rejected by the user - when and why? \\
        \bottomrule
    \end{tabular}
\end{table}

\begin{table}[t]
\scriptsize
\centering
    \caption{CQ modifiers for MQTO and their typical values.}
    \label{tab:cq-modifiers}
    \begin{tabular}{@{}p{2.0cm}p{4.0cm}p{5.9cm}@{}}
        \toprule
        Modifier ID & Meaning & Typical values \\
        \midrule
        plantScope        & context in terms of process, material and/or machine & method, material, machine \\
        timeFilter        & temporal filtering & time interval, latest, relative window \\
        itemHistoryFilter & filtering by item history & item identifier, item sequence, batch window \\
        materialFilter    & filter for material object IDs & list of material object IDs \\
        processFilter     & filter for process execution IDs & list of process execution IDs \\
        machineFilter     & filter for physical machine IDs & list of physical machine IDs \\
        statusFilter      & filter for threshold values & normal, warning, out-of-tolerance \\
        failureFilter     & filter for failure IDs & list of failure modes or actual failures \\
        logicMode         & combine modifiers with AND/OR & AND/OR \\
        outputMode        & answer format & list, table, count, exists \\
        direction         & asking forward or inverse & forward, inverse \\
        \bottomrule
    \end{tabular}
\end{table}

\begin{table}[t]
\scriptsize
\centering
    \caption{Additional FRs for MQTO.}
    \label{tab:additional-requirements}
    \begin{tabular}{@{}p{1cm}p{11cm}@{}}
        \toprule
        Req. ID & Requirement \\
        \midrule
        FR-01 & Box constraints for metrics are sufficient for the current scope. \\
        FR-02 & Actual items (physical objects) should carry identifiers (UIDs), as they may have counterparts in external databases. \\
        FR-03 & Timestamps and notes should be recorded for all kinds of events during troubleshooting. \\
        FR-04 & The ontology must explicitly connect quality management concepts, production-system context, and data-infrastructure entities to enable end-to-end traceability from defect observation to potential action. \\
        FR-05 & The model must distinguish generic specifications (blueprints) from actual concepts (physical objects and events) to support both reuse across plants and analysis of specific incidents. \\
        FR-06 & Key relations must be modelled so that conclusions remain explainable, including links from defect classes to hypotheses, indicators, context constraints, and countermeasures. \\
        FR-07 & Measurements, actuations and indicators must be interpreted together with process context (line, machine, tooling, material, operating conditions) to prevent decontextualized conclusions and support transfer with explicit boundary conditions. \\
        FR-08 & The ontology should be modular and extensible so that additional methods, equipment types, KPI definitions, or domain details can be added without redesigning the core connector structure. \\
        FR-09 & Modelling patterns should support practical queryability, including robust and understandable query formulations and reproducible competency-question evaluation in real troubleshooting workflows. \\
        FR-10 & Failure modes and countermeasures should be equipped with weights, to ensure compatibility with weighted methods such as FMEA. \\
        \bottomrule
    \end{tabular}
\end{table}

\section{Ontology Specification and Implementation}
\label{sec:4-implementation}
Following the implementation stage of LOT, this section presents the ontology artefact and summarises how the requirements from \cref{sec:3-requirements} shaped it.
We begin with the class diagram, highlight the main requirement-driven modelling decisions, justify the selected alignments, and report structural ontology metrics.
Reasoning outcomes and queryability are evaluated in \cref{sec:5-evaluation}.

\subsection{Class Diagram}
\label{sec:class-diagram}

\begin{figure}[t!]
    \centering
    {\sffamily \tiny \def\svgwidth{1.0\linewidth}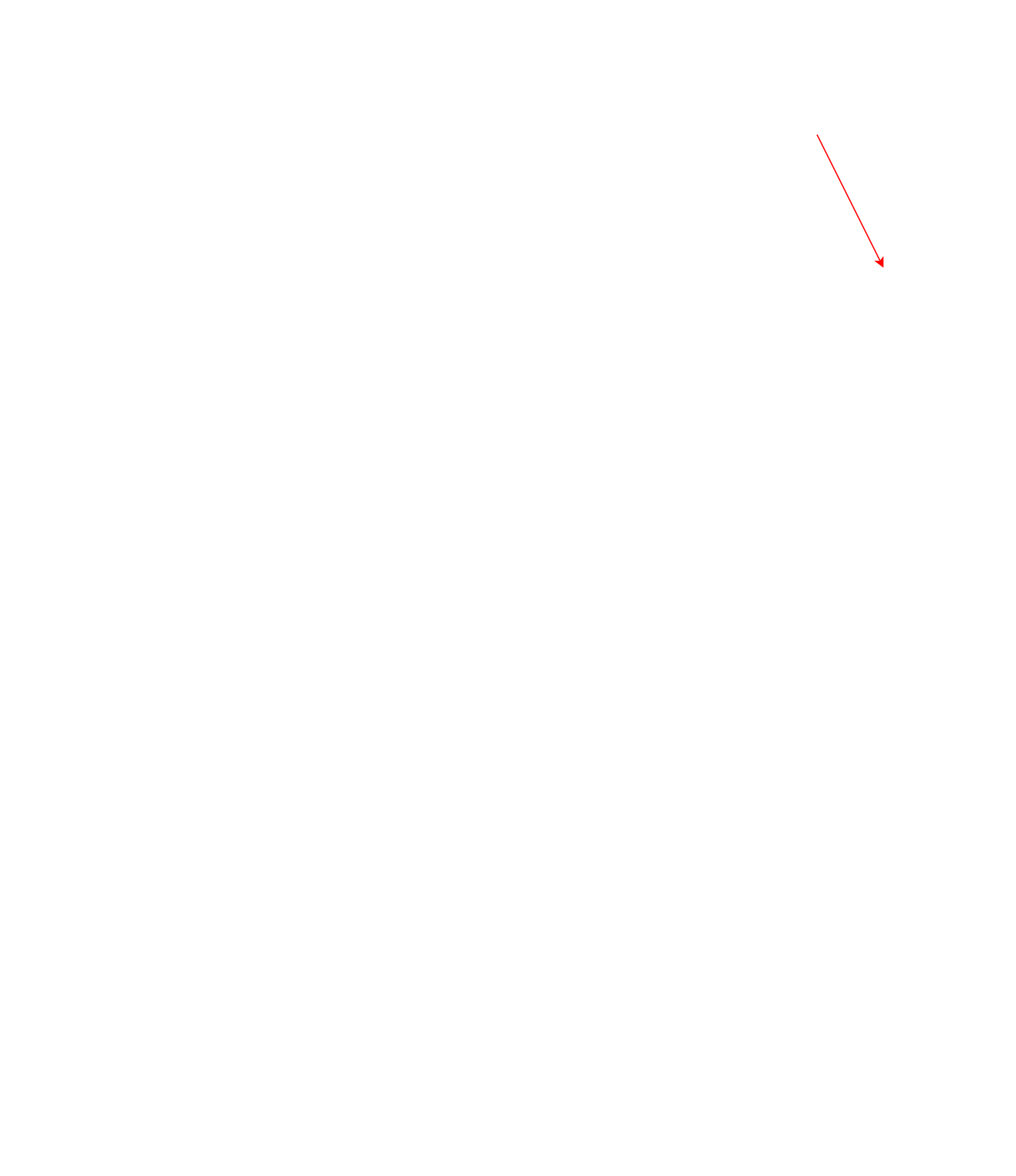}
    \caption{
        MQTO class diagram. Concepts and properties from upper ontologies are shown in their respective colours. Red arrows: Object properties introduced by MQTO; Black arrows: Subclassing introduced by MQTO.
    }
    \label{fig:class-diagram}
\end{figure}

\Cref{fig:class-diagram} presents the full class structure of MQTO with its two levels of abstraction.
The upper half shows the \emph{specified level} (\rdf{lis:Specified}), which captures reusable blueprints.
The lower half shows the \emph{actual level} (\rdf{lis:Actual}), which records specific events and assessments.
This specified/actual distinction follows the LIS pattern: \rdf{lis:Actual} concepts are linked to \rdf{lis:Specified} concepts via \rdf{lis:implements} (FR-05).

The central connector role in MQTO is played by the \rdf{mqto:Metric} class and its actual-level counterpart \rdf{mqto:MetricAssessment}.
An \rdf{mqto:Metric} connects upward to the quality management silo via \rdf{mqto:metricReferredBy} to \rdf{mqto:FailureMode}, and downward to the process data silo via \rdf{mqto:readsFrom} \rdf{mqto:Signal} (CQ-02, CQ-03, FR-04).

At the actual level, \rdf{mqto:MetricAssessment} connects to process data via \rdf{mqto:basedOn}, whose range is \rdf{mqto:DataEvent}, a named superclass of both \rdf{mqto:Observation} (subclass of \rdf{sosa:Observation}) and \rdf{mqto:Actuation} (subclass of \rdf{sosa:Actuation}) (CQ-06).
This anchors every metric evaluation in the W3C SOSA/SSN pattern.
Note that SOSA/SSN does not define a unified superclass for observations and actuations, but instead leaves this to domain ontologies.
The \rdf{mqto:raised} property connects threshold violations recorded by \rdf{mqto:MetricAssessment} to \rdf{mqto:FailureOccurrence} instances (CQ-10).

A single \rdf{mqto:Result} instance may carry several measured values as distinct data properties (e.g.\ temperature, pressure, and cycle time from one PLC cycle), thereby forming a dictionary of result values.
Each \rdf{mqto:Metric} declares a \rdf{mqto:resultProperty} pointer to select the specific data property it aggregates from \rdf{mqto:Result} instances (CQ-03, CQ-11).
This allows multiple metrics to be computed from the same observation stream without duplicating result data (FR-09).

Production context is captured through \rdf{mqto:FailureSourceCategory}, with subclasses \rdf{mqto:Machine}, \rdf{mqto:Manpower}, \rdf{mqto:Material}, \rdf{mqto:Measurement}, and \rdf{mqto:Method}, inspired by the Ishikawa categories (CQ-08, FR-07).
The classes for context, \rdfsplit{mqto:Failure}{SourceCategory}, \rdf{mqto:Machine}, \rdf{mqto:Material}, and \rdf{mqto:Method}, have actual-level counterparts \rdf{mqto:FailureSource}, \rdfsplit{mqto:PhysicalMachi}{ne}, \rdfsplit{mqto:Physical}{Material}, and \rdf{mqto:MethodExecution}.
\rdf{mqto:Manpower} and \rdf{mqto:Measurement} are kept as extension anchors, being out of scope for the use case in \cref{sec:6-demonstration}.
\rdf{mqto:Machine}, \rdf{mqto:PhysicalMachine}, \rdf{mqto:Material}, and \rdf{mqto:PhysicalMaterial} are declared as \rdf{lis:PhysicalObject} and \rdfsplit{sosa:FeatureOfInter}{est}, tying physical entities to measurement semantics, while \rdf{mqto:Method} and \rdf{mqto:MethodExecution} subclass \rdf{lis:Activity} for participant and sub-activity links.

\subsection{Alignment Rationale}
\label{sec:alignment-rationale-impl}

MQTO builds on LIS/IDO, SOSA/SSN, and PKO.
Alignment is intentionally partial in all three cases: only terms required by at least one CQ or FR are adopted.

\paragraph{LIS/IDO (production-system context alignment).}
LIS (Linked Industrial Systems ontology) and IDO (Industrial Data Ontology) supply the production context vocabulary needed to answer CQ-04, CQ-08, CQ-09, CQ-10, and satisfy FR-04.
The most central terms imported to MQTO are \rdf{lis:implements}, \rdf{lis:implementedBy}, and \rdfsplit{lis:participant}{In}.

The main alternative considered was IOF Core / BFO-aligned industrial ontologies (RMPFQ, MSDL), which provide a richer upper-level model but introduce a large import closure and require repositioning core classes under continuant/occurrent hierarchies unrelated to the present scope.
LIS/IDO offers the required structural properties without this overhead.

\paragraph{SOSA/SSN (observation and measurement alignment).}
The Sensor, Observation, Sample, and Actuator (SOSA) ontology, part of the W3C SSN standard, provides the canonical pattern for process data (observations, features of interest, and results) needed by CQ-06 and CQ-07.
The most central terms imported to MQTO are \rdf{sosa:Observation}, \rdf{sosa:Actuation}, \rdf{sosa:Result}, \rdf{sosa:FeatureOfInterest}, \rdf{sosa:hasResult}, and \rdf{sosa:isResultOf}.
MQTO introduces \rdf{mqto:DataEvent} as a named superclass of \rdf{mqto:Observation} and \rdf{mqto:Actuation}, mirroring the \rdf{mqto:Property} pattern (which bridges \rdf{mqto:ObservableProperty} and \rdf{mqto:ActuableProperty}), so that \rdf{mqto:basedOn} can cover both observation- and actuation-based metric assessments.

Alternatives considered include the RDF Data Cube vocabulary (QB), which targets statistical datasets but lacks the sensor-procedure-result pattern needed for individual metric evaluations at runtime, and QUDT, which we treat as an optional extension for unit annotation rather than a structural commitment in MQTO.
SOSA was preferred as a W3C Recommendation widely adopted in industrial IoT settings.

\paragraph{PKO (quality management alignment).}
Countermeasures require ordered execution steps (CQ-05); we reuse PKO for this purpose.
MQTO imports
\rdf{pko:Procedure},
\rdf{pplan:Step},
\rdf{pko:ProcedureExecution}), and
\rdf{pko:StepExecution},
along with their connecting object properties.
MQTO derives the respective specified-level subclasses \rdf{mqto:Countermeasure} and \rdf{mqto:CountermeasureStep}, and actual-level subclasses \rdf{mqto:CountermeasureExecution} and \rdf{mqto:CountermeasureStepExecution}.
At the specified level, \rdf{mqto:Countermeasure} uses the OWL-native list pattern (\rdf{mqto:CountermeasureStepList}, \rdf{mqto:first}, \rdf{mqto:rest}) to enable step reusability; at the execution level, PKO's \rdf{pko:nextStepExecution} and \rdfsplit{pko:previousStep}{Execution} provide direct traversal.

The alternative IOF-maint (cf.~\cref{sec:2-related-work}) covers failure and maintenance concepts at a foundational level but does not define ordered step-execution chains, and its BFO alignment would introduce a large import closure.
PKO was selected for its compact step-sequencing pattern that directly satisfies CQ-05.

Taken together, the three alignments largely cover the three information silos shown in \cref{fig:graphical-abstract}: LIS/IDO provides the production context, SOSA/SSN supports process data semantics, and PKO contributes procedural quality management knowledge (FR-04).
MQTO completes the picture with its \rdf{mqto:Metric}/\rdfsplit{mqto:Metric}{Assessment} and \rdfsplit{mqto:Failure}{Mode}/\rdfsplit{mqto:Failure}{Occurrence} concepts, forming the central connector in the ontology (FR-06).

\subsection{Technical Characteristics}
\paragraph{Ontology metrics.}
MQTO comprises 27 classes, 36 object properties, 17 datatype properties, and 1 named individual (\rdf{mqto:nil}, the sentinel of the OWL-native list pattern), totalling 747 triples in the serialised file.
Structural axioms include 88 \rdf{rdfs:subClassOf} assertions on \rdf{mqto:}-namespaced classes and 87 \rdf{rdfs:domain}/\rdf{rdfs:range} declarations.
The ontology imports two external modules: \texttt{ido-ssn/0.1} (integrating LIS/IDO and SOSA/SSN) and \texttt{pko/1.0.0} (Procedural Knowledge Ontology).
MQTO's own axioms use $\mathcal{ALCHI}(\mathbf{D})$ constructs (concept constructors, role hierarchy, inverse properties, and datatypes); with imports the combined expressivity is $\mathcal{SRIN}(\mathbf{D})$ (202 logical axioms locally, 765 in the import closure).
The ontology is consistent under the Pellet reasoner with all \rdf{mqto:}-namespaced classes satisfiable; see \cref{sec:5-evaluation} for logical-validation details.
OWL~2~DL profile checking reports minor metadata-level deviations (Dublin Core property punning from PKO, and the intentional use of \rdf{rdf:Property} as the range of \rdf{mqto:resultProperty}); neither affects reasoning.

\paragraph{Implementation details.}
The ontology is serialised in Turtle and available in additional formats (RDF/XML, N-Triples, JSON-LD) via content negotiation at \url{https://w3id.org/mqto}.
It was developed using Prot\'{e}g\'{e}~5.5 and validated with the Pellet reasoner.
Ontology metadata follows Dublin Core Terms (\rdf{dcterms:}).
Term labels and definitions were drafted using an LLM-based guided generation approach~\cite{ESWC2024} and subsequently reviewed and corrected by domain experts.
In accordance with LOT, documentation was generated with WIDOCO and published automatically via OnToology.

\section{Evaluation, Reusability and Extensibility}
\label{sec:5-evaluation}
We evaluate MQTO through syntactic and logical validation, and FAIRness assessment in \cref{ssec:validation-quality-metrics}.
We check CQ coverage in \cref{ssec:competency-question-coverage}, and analyse reusability and extensibility characteristics in \cref{ssec:reusability-extensibility}.

\subsection{Validation and Quality Metrics}
\label{ssec:validation-quality-metrics}

\paragraph{Syntactic and logical validation.}
The ontology passes syntactic validation via OnToology's~\cite{OnToology} automated RDF/OWL syntax checks.
Logical consistency verification using the Pellet~\cite{Pellet} reasoner confirms that all MQTO-defined classes are satisfiable and the ontology is consistent under OWL 2 DL semantics.
Two classes from the imported \texttt{ido-ssn} module (\rdf{ssn:Input}, \rdf{ssn:Output}) are inferred unsatisfiable due to a known integration conflict; this has no practical impact, as neither is referenced in any MQTO axiom, and the issue is expected to be resolved by the forthcoming SOSA~2023 revision.

\paragraph{FAIRness assessment.}
Following LOT, we evaluate MQTO's adherence to FAIR principles using FOOPS!~\cite{Garijo2021}.
MQTO scores 91\% overall (Findable 8/9, Accessible 2/3, Interoperable 3/3, Reusable 8.83/9), supported by persistent w3id.org identifiers, comprehensive metadata, standard serialisations (Turtle, RDF/XML, JSON-LD), and integration with established vocabularies (LIS/IDO, SOSA/SSN, PKO).
The remaining gaps reflect pending inclusion in the Linked Open Vocabularies (LOV) registry (submitted, awaiting inclusion); under Reusable, \rdf{dcterms:source} is absent because MQTO is an original connector ontology rather than a derivation of a single prior resource.

\subsection{Competency Question Coverage}
\label{ssec:competency-question-coverage}

We implemented all 13 elementary CQs from \cref{sec:3-requirements} as SPARQL queries, available in the project repository at \url{https://github.com/dg-assist/mqto/tree/main/competency-questions} together with an example dataset that exercises every query.

\paragraph{Example dataset.}
The dataset covers all five \rdf{mqto:FailureSourceCategory} subclasses, and exercises
\begin{inparaenum}[(i)]
    \item
        observation- and actuation-based metric assessments,
    \item
        causal chains at three strength levels (\rdfsplit{mqto:causes}{Strongly}, \rdfsplit{mqto:causes}{Moderately}, \rdfsplit{mqto:causes}{Weakly}),
    \item
        shared \rdf{mqto:CountermeasureStep} instances across multiple procedures, and
    \item
        both completed and aborted countermeasure executions (CQ-13).
\end{inparaenum}

Since the deployment operates on confidential production data through a domain-specific application ontology extending MQTO (see~\cref{sec:6-demonstration}), this synthetic dataset reproduces representative structures and query patterns at the connector-ontology level.

The example dataset materialises key entailments (inverse properties, sub-property hierarchies, superclass types) so that CQs are evaluable with plain SPARQL~1.1 without requiring a reasoner; these entailments fall within OWL~RL and are natively supported by common triple stores, so in deployment a lightweight rule-based reasoner or materialisation step derives them automatically.

\begin{figure}[t]
\begin{lstlisting}[language=SPARQL,aboveskip=0pt,belowskip=0pt]
PREFIX mqto: <https://w3id.org/mqto#>
PREFIX rdfs: <http://www.w3.org/2000/01/rdf-schema#>
PREFIX lis:  <http://rds.posccaesar.org/ontology/lis14/rdl/>

SELECT ?metric ?metricLabel ?calculatedValue ?failureType ?failureLabel ?occurrenceTime
WHERE {
  ?ma a mqto:MetricAssessment ;
      lis:implements ?metric ;
      mqto:calculatedValue ?calculatedValue ;
      mqto:raised ?fo .
  ?metric rdfs:label ?metricLabel .
  ?fo a mqto:FailureOccurrence ;
      lis:implements ?failureType ;
      mqto:occurrenceTime ?occurrenceTime .
  ?failureType rdfs:label ?failureLabel .
} ORDER BY DESC(?occurrenceTime)
\end{lstlisting}
\caption{CQ-10: SPARQL query tracing metric assessments that triggered failure occurrences.}
\label{lst:cq10}
\end{figure}

As a representative example, CQ-10 (\cref{lst:cq10}) demonstrates a core connector capability, i.e., the tracing of the metric-to-failure path that links the process-data and quality-management silos.
Starting from \rdf{mqto:MetricAssessment} instances (the runtime evaluations of metrics over process data), the query follows \rdf{mqto:raised} to the \rdf{mqto:FailureOccurrence} they triggered, and uses \rdf{lis:implements} on both sides to recover the underlying \rdf{mqto:Metric} and \rdf{mqto:FailureMode} specifications.
This illustrates how MQTO's metric connector turns threshold violations into traceable, queryable evidence-to-diagnosis links; production context can be joined in through additional patterns when needed (cf.\ \cref{sec:6-demonstration}).

Against the example dataset, all 13 queries return non-empty results.
All queries are flat graph patterns without complex property paths or nested subqueries, confirming that MQTO's structure supports practical queryability without a reasoner or elaborate query engineering (FR-09).
Beyond CQs, all 10 FRs from \cref{sec:3-requirements} are satisfied; detailed mappings are documented in the project repository \url{https://w3id.org/mqto/git}.
The core contribution is FR-04: MQTO bridges the three silos through the \rdf{mqto:Signal}/\rdf{mqto:Metric}/\rdfsplit{mqto:Failure}{Mode} chain, underpinned by \rdfsplit{mqto:FailureSource}{Category}, enabling contextualised end-to-end traceability from sensor readings to countermeasures.

\subsection{Reusability and Extensibility}
\label{ssec:reusability-extensibility}

MQTO's abstraction from die-casting specifics to domain-independent patterns ensures reusability: the three-silo connector structure applies to any discrete manufacturing process with quality inspection and troubleshooting/maintenance workflows.

Adaptation to other domains (e.g., injection moulding, CNC machining, additive manufacturing) requires:
\begin{inparaenum}[(i)]
\item Specialising \rdf{mqto:Machine}, \rdf{mqto:Material}, \rdf{mqto:Method} with domain-specific equipment types, material classes, and process operations;
\item Defining domain/use case-relevant \rdf{mqto:FailureMode} types, \rdf{mqto:Metric} specifications, and \rdf{mqto:Signal} channels; and
\item Creating \rdf{mqto:Countermeasure} libraries appropriate to the domain's remediation practices.
\end{inparaenum}

The core connector structure remains unchanged.
This generalisability is empirically grounded: MQTO was derived by abstracting from a working domain-specific semantic model for high-pressure die-casting~\cite{SENTIS2025} and, with the application in \cref{sec:6-demonstration}, confirms that the connector patterns capture real industrial requirements.

MQTO's connector design provides natural integration points with complementary ontologies.
For example, unit modelling can be added by subclassing \rdf{mqto:Signal} jointly with \rdf{qudt:QuantityKind}%
; maintenance workflows can connect via \rdf{mqto:Countermeasure}/\rdfsplit{mqto:Countermeasure}{Execution} aligned with IOF-maint activity semantics; and asset lifecycle data from Semantic AAS or ISO~15926-based models can attach to \rdf{mqto:PhysicalMachine}/\rdf{mqto:PhysicalMaterial} through their shared \rdf{sosa:FeatureOfInterest} superclass.
These integrations require no changes to the MQTO core, validating the modular design (FR-08).

\subsection{Publication and Maintenance}
\label{sec:5-maintenance}
Following LOT, this section covers the final two phases: publication and maintenance.
MQTO is published at \url{https://w3id.org/mqto/1.0}.
Content negotiation serves browsers the WIDOCO-generated HTML documentation and WebVOWL visualisation, and serves ontology tools and SPARQL engines the raw Turtle file.
Documentation is regenerated automatically by OnToology, and LOV registration has been submitted.
The ontology follows semantic versioning: backwards-compatible additions (new classes, properties, etc.) are released as minor versions (1.$x$), while breaking changes require a new major version ($x$.0).
Community contributions via GitHub Issues and Pull Requests are welcome (bug reports, CQ proposals, alignment suggestions).
Beyond DG~Assist, both Siemens and AIT will continue to use and maintain MQTO in future manufacturing research and industrial applications.

\section{Example in Die-Casting Use Case}
\label{sec:6-demonstration}

To demonstrate MQTO's role as a cross-domain connector, we instantiate it in an application ontology for a real die-casting use case deployed at TCG Unitech in DG~Assist (cf.~\cref{sec:1-introduction}), and outline the end-to-end traceability workflow from casting defect observations to countermeasures.

\begin{figure}[t]
    \centering
    {\sffamily \tiny \def\svgwidth{0.8\linewidth}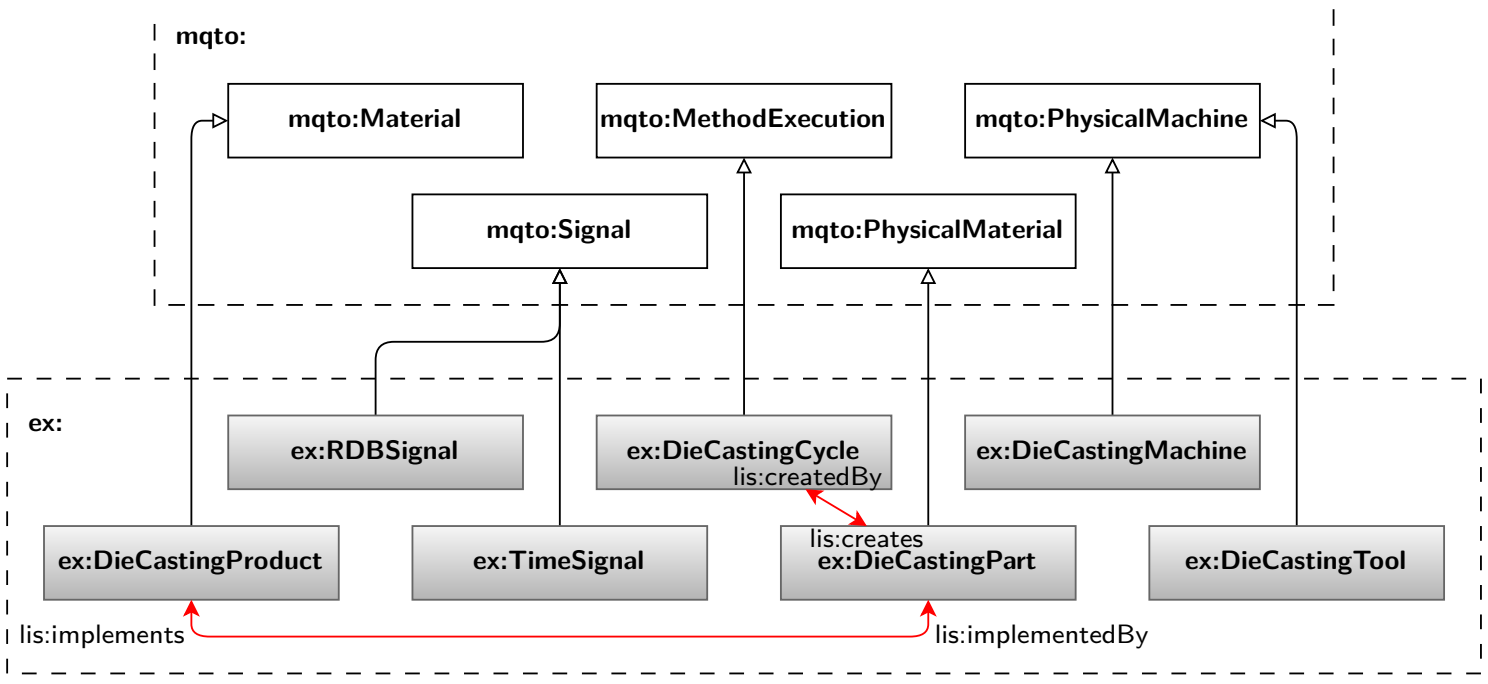}
    \caption{Class diagram of the application ontology (namespace \rdf{ex:}) for the die-casting use case, which is based on MQTO. Red arrows: Object properties; Black arrows: Subclassing.}
    \label{fig:class-diagram-use-case}
\end{figure}

\paragraph{Application Ontology.}
\Cref{fig:class-diagram-use-case} shows the application ontology (\rdf{ex:} namespace).
We extend \rdf{mqto:Signal}, \rdf{mqto:PhysicalMachine}, \rdf{mqto:Material}, \rdfsplit{mqto:Physical}{Material}, and \rdf{mqto:MethodExecution} to fit the plant's data landscape.
The subclass \rdfsplit{ex:DieCasting}{Product} models a die-cast product specification carrying product-specific information from the underlying databases; \rdf{ex:RDBSignal} and \rdf{ex:TimeSignal} model access to source-specific data.
Dedicated classes \rdfsplit{ex:DieCasting}{Cycle}, \rdf{ex:DieCastingPart}, \rdf{ex:DieCastingMachine}, and \rdf{ex:DieCastingTool} capture the casting context, enabling \rdf{lis:creates} links from \rdf{ex:DieCastingCycle} to \rdf{ex:DieCastingPart}, where each part \rdf{lis:implements} its specified \rdfsplit{ex:DieCasting}{Product}.

\paragraph{Practical Example.}
The following example shows an end-to-end troubleshooting workflow.
Initial situation: a line worker reports porosity defects on an aluminium die-cast part produced on machine~4115.
A recommender system using the application ontology (cf.~\cref{fig:class-diagram-use-case}; based on MQTO, cf.~\cref{fig:class-diagram}) performs the following steps.
Due to space limitations, only one SPARQL query is shown.
\begin{enumerate}
    \item
        Starting from \rdf{ex:obs_porosity_001}, an \rdf{mqto:Observation} that detected porosity on a given \rdf{ex:DieCastingPart}, \rdf{ex:newPart}, the system looks up any \rdf{mqto:Metric} that \rdf{mqto:readsFrom} a \rdf{mqto:Signal} (here, \rdf{ex:RDBSignal}) \rdf{lis:implementedBy} the corresponding \rdf{mqto:Property}, to which the observation belongs. SPARQL version:~\cref{lst:example-step1}.
    \item
        The system retrieves the \rdf{mqto:Metric} \emph{``Last 10 Parts porous''} that checks a porosity threshold over the last ten \rdf{ex:DieCastingCycle}s.
        It computes the metric by its referenced method (CQ-11) and creates a \rdfsplit{mqto:Metric}{Assessment}.
    \item
        If the \rdf{mqto:MetricAssessment} is negative, it triggers instantiation of a specific \rdf{mqto:FailureOccurrence} that \rdf{lis:implements} the \rdfsplit{mqto:Failure}{Mode} \emph{``Porosity detected''}, which in turn \rdf{mqto:refersToMetric} back to the metric.
        The \rdf{mqto:FailureOccurrence} is linked to the triggering \rdf{mqto:MetricAssessment} by \rdf{mqto:raised}, preserving evidence-to-diagnosis traceability.
    \item
        From the \rdf{mqto:FailureMode} \emph{``Porosity detected''}, the system traverses the causal graph backwards along the \rdf{mqto:causedBy} property to find candidate root causes.
        Paths are retained until either a \rdf{mqto:FailureMode} with a positively-assessed \rdf{mqto:Metric} is found or no predecessor exists.
        Any \rdf{mqto:FailureMode} that is \rdf{mqto:mitigatedBy} a \rdf{mqto:Countermeasure} serves as a candidate root cause.
        Example candidates are \emph{``Melt temperature too high''}, \emph{``Injection pressure too low''}, and \emph{``Contaminated alloy batch''}.
    \item
        For each retained path to a \rdf{mqto:Countermeasure}, the system computes a recommendation score from path length, encoded probabilities, and configurable weights.
        Actions supported by shorter, stronger explanations rank higher; in this example, melt-temperature stabilisation measures lead.
        Each selected \rdf{mqto:Countermeasure} is instantiated as a \rdf{mqto:CountermeasureExecution} and ranked by this score.
    \item
        Top-ranked recommendations are displayed for line workers, along with the originating \rdf{mqto:FailureMode}, causal path, and prescribed procedure (\rdf{mqto:CountermeasureStepList}).
\end{enumerate}
\begin{figure}[t]
\begin{lstlisting}[language=SPARQL,aboveskip=0pt,belowskip=0pt]
PREFIX ex: <http://www.example.com/ns/>
PREFIX mqto: <https://w3id.org/mqto#>
PREFIX lis:  <http://rds.posccaesar.org/ontology/lis14/rdl/>
PREFIX sosa: <http://www.w3.org/ns/sosa/>
PREFIX ssn: <http://www.w3.org/ns/ssn/>

SELECT DISTINCT ?metric
WHERE {
  ?metric a mqto:Metric ; mqto:readsFrom/lis:implementedBy ?property .
  ex:obs_porosity_001 a mqto:Observation ; sosa:observedProperty ?property .
  ?property a mqto:Property ; ssn:isPropertyOf ex:newPart .
  ex:newPart a ex:DieCastingPart .
}
\end{lstlisting}
\caption{SPARQL query for step 1 of the practical example.}
\label{lst:example-step1}
\end{figure}
Final situation: line workers choose and execute a recommended \rdfsplit{mqto:Counter}{measureExecution} depending on their expertise level, while the system automatically logs \rdfsplit{mqto:Countermea}{sureStepExecution}s.

This workflow demonstrates MQTO's core value proposition: starting from a specific observation, the knowledge graph supports
\begin{inparaenum}[(i)]
    \item traversal of the causal hypothesis space, i.e.~RCA,
    \item systematic pruning of branches using metric assessments and production context, and
    \item ranking of countermeasures
\end{inparaenum}
without manual cross-referencing across disconnected silos.

\section{Conclusion and Outlook}
\label{sec:7-conclusion}
We have presented MQTO, a connector ontology bridging three previously siloed domains, namely quality management, data infrastructure, and production context, to enable traceable, queryable manufacturing troubleshooting.
While demonstrated on die-casting, MQTO is domain-independent and directly applicable to any discrete manufacturing process with quality inspection workflows.
The evaluation confirms correctness, FAIRness (91\%), and practical utility: all 13~CQs are answerable with flat SPARQL patterns, and a die-casting example shows end-to-end traceability in a realistic industrial scenario.
Current limitations include the synthetic-dataset evaluation (production data is confidential) and the absence of third-party adoption evidence for this newly published resource.
Future work targets migration to SOSA~2023 (resolving the inherited \texttt{ido-ssn} unsatisfiability), alignment with IOF-maint for maintenance interoperability, and community-driven extension to additional manufacturing domains.

\paragraph*{Resource Availability Statement.}
The MQTO ontology is openly available under the Apache License~2.0;
version~1.0 described in this paper is archived on Zenodo~\url{https://doi.org/10.5281/zenodo.19571023}
and accessible via the persistent URI \url{https://w3id.org/mqto/1.0}.
The 13 SPARQL CQ queries and the example dataset exercising
them are available in the source repository at \url{https://w3id.org/mqto/git}.

\begin{credits}
\subsubsection{\ackname}
This work was conducted within the Austrian research project DG Assist (FFG project number: FO999899053). 
This project is funded by the Federal Ministry for Climate Protection, Environment, Energy, Mobility, Innovation and Technology, BMK, and is carried out as part of the Production of the Future programme.

\subsubsection{Declaration of Use of Generative AI.}
During the preparation of this work, the authors used Claude (Anthropic) and ChatGPT (OpenAI) to: draft ontology term labels and definitions following the approach in~\cite{ESWC2024}, generate SPARQL competency-question queries, draft and revise paper text, and improve writing style.
All generated content was reviewed, verified, and edited by the authors, who take full responsibility for the publication’s content.

\end{credits}

\bibliographystyle{splncs04}
\bibliography{bibliography}

\begin{thebibliography}{10}
\providecommand{\url}[1]{\texttt{#1}}
\providecommand{\urlprefix}{URL }
\providecommand{\doi}[1]{https://doi.org/#1}

\bibitem{OnToology}
Alobaid, A., Garijo, D., Poveda-Villal{\'o}n, M., Santana-Perez, I.,
  Fern{\'a}ndez-Izquierdo, A., Corcho, O.: Automating ontology engineering
  support activities with {OnToology}. Journal of Web Semantics  \textbf{57},
  100472 (2019). \doi{10.1016/j.websem.2018.09.003}

\bibitem{Arp2015BFO}
Arp, R., Smith, B., Spear, A.D.: Building Ontologies with Basic Formal
  Ontology. MIT Press (2015)

\bibitem{SemanticAAS}
Bader, S.R., Maleshkova, M.: The semantic asset administration shell. arXiv
  preprint arXiv:1909.00690 (2019). \doi{10.48550/arXiv.1909.00690}

\bibitem{SENTIS2025}
Bischof, S., Filtz, E., Parreira, J.X., R{\"o}tzer, F., Steyskal, S., Strommer,
  S.: On a semantic model and knowledge graph based approach to enable
  transparency, explainability, and auditability for high-pressure die-casting.
  In: First International Workshop on Leveraging SEmaNtics for Transparency in
  Industrial Systems (SENTIS). CEUR Workshop Proceedings, vol.~4064, pp.~1--9.
  Vienna, Austria (Sep 2025),
  \url{https://ceur-ws.org/Vol-4064/SENTIS-paper2.pdf}

\bibitem{ESWC2024}
Bischof, S., Filtz, E., Parreira, J.X., Steyskal, S.: {LLM}-based guided
  generation of ontology term definitions. In: The Semantic Web: ESWC 2024
  Satellite Events. pp. 133--137. Cham (2025).
  \doi{10.1007/978-3-031-78952-6_13}

\bibitem{defectont}
Carraturo, M., Mazzullo, A.: An ontology for defect detection in metal additive
  manufacturing (2022), \url{https://arxiv.org/abs/2210.04772}

\bibitem{Carriero2025}
Carriero, V.A., Scrocca, M., Baroni, I., Azzini, A., Celino, I.: Procedural
  knowledge ontology ({PKO}). In: The Semantic Web -- 22nd European Semantic
  Web Conference, {ESWC} 2025, Proceedings, Part {II}. pp. 334--350. LNCS,
  Springer (2025). \doi{10.1007/978-3-031-94578-6_19}

\bibitem{ts-pattern-ontology}
Farahani, M.A., McCormick, M., Gianinny, R., Hudacheck, F., Harik, R., Liu, Z.,
  Wuest, T.: Time-series pattern recognition in smart manufacturing systems: A
  literature review and ontology. Journal of Manufacturing Systems
  \textbf{69},  208--241 (2023). \doi{10.1016/j.jmsy.2023.05.025}

\bibitem{QUDT-QuantitiesUnits}
Flater, D.: Architecture for software-assisted quantity calculus. Computer
  Standards \& Interfaces  \textbf{56},  144--147 (2018).
  \doi{10.1016/j.csi.2017.10.002}

\bibitem{Fleiner2025}
Fleiner, C., Yang, D., Vandevelde, S., Vennekens, J.: A domain ontology for
  ishikawa diagrams to enhance root cause analysis. In: The Semantic Web, ISWC
  2025 -- 24th International Semantic Web Conference, Proceedings. LNCS, vol.
  16141, pp. 258--275. Springer Nature (2025).
  \doi{10.1007/978-3-032-09530-5_15}

\bibitem{Garijo2021}
Garijo, D., Corcho, O., Poveda-Villal{\'o}n, M.: {FOOPS!}: An ontology pitfall
  scanner for the {FAIR} principles. In: International Semantic Web Conference
  (ISWC) 2021: Posters, Demos, and Industry Tracks. {CEUR} Workshop
  Proceedings, vol.~2980. CEUR-WS.org (2021),
  \url{http://ceur-ws.org/Vol-2980/paper321.pdf}

\bibitem{SOSA-SSN}
Haller, A., Janowicz, K., Cox, S., Phuoc, D.L., Taylor, K., Lefran{\c{c}}ois,
  M.: Semantic sensor network ontology. W3C Recommendation (2017),
  \url{https://www.w3.org/TR/vocab-ssn/}

\bibitem{structured-phm}
Hendriks, J., Azarm, M., Dumond, P.: Structured data ontology for {AI} in
  industrial asset condition monitoring. Journal of Sensor and Actuator
  Networks  \textbf{13}(2), ~23 (2024). \doi{10.3390/JSAN13020023}

\bibitem{ISO23726-OBI}
Hodkiewicz, M., Neumann, A.: Ontology-based interoperability for industrial
  data. Public draft for ISO 23726-1, PCA POSC-Caesar Association (2025),
  \url{https://pca-posc-caesar-association.github.io/Public_ISO23726-1/latest/}

\bibitem{iof-maint-tech}
Hodkiewicz, M., Woods, C., Selway, M., Stumptner, M.: Industrial ontology
  foundry ({IOF}) maintenance reference ontology. Web publication/site,
  Industrial Ontology Foundry (2024). \doi{10.26182/chzp-vs60}

\bibitem{iof-maint}
Hodkiewicz, M., Woods, C., Selway, M., Stumptner, M.: {IOF-maint} -- modular
  maintenance ontology (2024), \url{https://arxiv.org/abs/2404.05224}

\bibitem{IEC60812}
{IEC}: {IEC} 60812:2018 -- failure modes and effects analysis ({FMEA} and
  {FMECA}). International Standard IEC 60812:2018, International
  Electrotechnical Commission (2018)

\bibitem{jeleniewskiParameterInterdependenciesKnowledge2024}
Jeleniewski, T., Reif, J., Gehlhoff, F., Fay, A.: Parameter interdependencies
  in knowledge graphs for manufacturing processes. In: 2024 IEEE 29th
  International Conference on Emerging Technologies and Factory Automation
  (ETFA). pp.~1--8 (Sep 2024). \doi{10.1109/ETFA61755.2024.10711066}

\bibitem{kesslerFlexibleModelingExecution2024}
Kessler, I., Perzylo, A.: Flexible modeling and execution of semantic
  manufacturing processes for robot systems. In: 2024 IEEE 29th International
  Conference on Emerging Technologies and Factory Automation (ETFA). pp.~1--8
  (Sep 2024). \doi{10.1109/ETFA61755.2024.10710791}

\bibitem{ontologies-i4}
Kumar, V.R.S., Khamis, A., Fiorini, S., Carbonera, J.L., Alarcos, A.O., Habib,
  M., Goncalves, P., Li, H., Olszewska, J.I.: Ontologies for industry 4.0. The
  Knowledge Engineering Review  \textbf{34} (2019).
  \doi{10.1017/S0269888919000109}

\bibitem{ISO15926Overview}
Leal, D.: {ISO} 15926 ``life cycle data for process plant'': An overview. Oil
  \& Gas Science and Technology  \textbf{60}(4),  629--637 (2005).
  \doi{10.2516/ogst:2005045}

\bibitem{semantic-maintenance-model}
May, G., Cho, S., Majidirad, A., Kiritsis, D.: A semantic model in the context
  of maintenance: A predictive maintenance case study. Applied Sciences
  \textbf{12}(12), ~6065 (2022). \doi{10.3390/app12126065}

\bibitem{PROVO-Rationale}
Moreau, L., Groth, P., Cheney, J., Lebo, T., Miles, S.: The rationale of
  {PROV}. Journal of Web Semantics  \textbf{35},  235--257 (2015).
  \doi{10.1016/j.websem.2015.04.001}

\bibitem{wire-harness-onto}
Nagy, L., Ruppert, T., Abonyi, J.: Ontology-based analysis of manufacturing
  processes: Lessons learned from the case study of wire harness production.
  Complexity  \textbf{2021}(1) (2021). \doi{10.1155/2021/8603515}

\bibitem{Poveda2022}
Poveda{-}Villal{\'{o}}n, M., Fern{\'{a}}ndez{-}Izquierdo, A.,
  Fern{\'{a}}ndez{-}L{\'{o}}pez, M., Garc{\'{\i}}a{-}Castro, R.: {LOT:} an
  industrial oriented ontology engineering framework. Engineering Applications
  of Artificial Intelligence  \textbf{111},  104755 (2022).
  \doi{10.1016/J.ENGAPPAI.2022.104755}

\bibitem{extruont}
Ram{\'i}rez-Dur{\'a}n, V.J., Berges, I., Illarramendi, A.: {ExtruOnt}: An
  ontology for describing a type of manufacturing machine for industry 4.0
  systems. Semantic Web  \textbf{11}(6),  887--909 (2020).
  \doi{10.3233/SW-200376}

\bibitem{data-evolution-dt}
Ren, Z., Shi, J., Imran, M.: Data evolution governance for ontology-based
  digital twin product lifecycle management. IEEE Transactions on Industrial
  Informatics  \textbf{19}(2),  1791--1802 (2023).
  \doi{10.1109/TII.2022.3187715}

\bibitem{Pellet}
Sirin, E., Parsia, B., Grau, B.C., Kalyanpur, A., Katz, Y.: Pellet: A practical
  {OWL-DL} reasoner. Journal of Web Semantics  \textbf{5}(2),  51--53 (2007).
  \doi{10.1016/j.websem.2007.03.004}

\bibitem{core-production-equipment}
Vlasenko, L., Lutska, N., Zaiets, N., Korobiichuk, I., Hrybkov, S.: Core
  ontology for describing production equipment according to intelligent
  production. Applied System Innovation  \textbf{5}(5), ~98 (2022).
  \doi{10.3390/ASI5050098}

\bibitem{maint-activity}
Woods, C., Selway, M., Bikaun, T., Stumptner, M., Hodkiewicz, M.: An ontology
  for maintenance activities and its application to data quality. Semantic Web
  \textbf{15}(2),  319--352 (2024). \doi{10.3233/SW-233299}

\end{thebibliography}
\end{document}